\documentclass[letterpaper,10pt,conference]{ieeeconf}
\IEEEoverridecommandlockouts
\usepackage[T1]{fontenc}
\usepackage{mathptmx}

\DeclareSymbolFont{cmexsum}{OMX}{cmex}{m}{n}
\DeclareMathSymbol{\sum}{\mathop}{cmexsum}{"50}
\usepackage{amsmath,amssymb}

\DeclareMathAlphabet{\vect}{OT1}{ptm}{b}{it}
\usepackage{graphicx,booktabs,array,tabularx,multirow,url,xcolor,cite}
\newcolumntype{C}{>{\centering\arraybackslash}X}
\usepackage[nopatch=footnote]{microtype}

\usepackage{placeins}
\usepackage{stfloats}
\usepackage{needspace}
\usepackage[bookmarks=false,hidelinks]{hyperref}
\hypersetup{pdftitle={STAR: Sensing Transport Across Regions for Robotic Gas Source Localization},pdfauthor={Mengsheng Wang; Quanqi Zheng; Lei Chen}}
\newcommand{\argmax}{\mathop{\mathrm{arg\,max}}}
\DeclareMathOperator{\med}{median}

\title{\LARGE\bfseries STAR: Sensing Transport Across Regions\\for Robotic Gas Source Localization}
\author{Mengsheng Wang$^{1}$, Quanqi Zheng$^{1}$, and Lei Chen$^{2}$%
\thanks{This work was supported in part by the National Natural Science Foundation
of China under Grants 62088101 and 62003015.
\textit{(Corresponding author: Lei Chen.)}}%
\thanks{$^{1}$Mengsheng Wang and Quanqi Zheng are with the School of Automation,
Beijing Institute of Technology, Beijing 100081, China
(e-mail: \mbox{wmsbit@bit.edu.cn}; \mbox{zqqbit@bit.edu.cn}).}%
\thanks{$^{2}$Lei Chen is with the School of Artificial Intelligence,
Beijing Institute of Technology, Beijing 100081, China
(e-mail: bit\_chen@bit.edu.cn).}%
}
\date{}

\centerfigcaptionsfalse

\begin{document}
\maketitle
\thispagestyle{empty}\pagestyle{empty}\raggedbottom

\begin{abstract}

\looseness=1 Locating gas leaks is important for industrial safety and emergency response.
Recirculating airflow around obstacles can carry gas away from a leak, so
robots may repeatedly encounter high concentrations as they move farther from
the source. We present Sensing Transport Across Regions (STAR), a hierarchical
multi-robot method that uses paired gas concentration
and wind measurements to evaluate gas transport rather than concentration
alone. STAR proposes candidate regions from an initial survey, compares gas
inflow and outflow across their boundaries to identify a source-containing
region, and localizes the source within it. We evaluate STAR in simulations with
different obstacle layouts and gas dispersion models. In the baseline
comparison, STAR achieves a lower mean localization error than PMFS. In
real-world experiments, a team of physical robots consistently selects a region
containing the carbon dioxide source and estimates its position using onboard
measurements. These experiments demonstrate the practical effectiveness of STAR
for gas source localization.
\end{abstract}

\section{Introduction}
\label{sec:introduction}

\label{sec:related}

\begin{figure}[t]
\centering

\includegraphics[width=\linewidth]{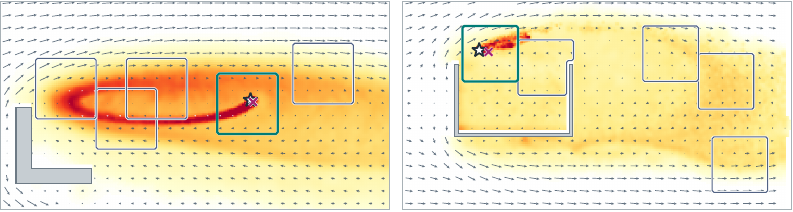}
\caption{\looseness=-1Gas accumulates away from the source in recirculating airflow.
Stars mark the sources, and outlines indicate candidate regions proposed by STAR.}
\label{fig:teaser}
\end{figure}

In industrial facilities, maintenance crews need to locate the source of a gas leak
to isolate and repair the faulty component.
Because many hazardous gases are invisible,
workers searching for the source may enter a contaminated area without realizing it.
Mobile robots can sample the air in the affected area
while personnel remain at a safe distance.
As Fig.~\ref{fig:teaser} illustrates, recirculating airflow
around an obstacle can carry gas away from a leak and allow it to accumulate in
source-free areas.
Robots tracing the plume upwind may therefore encounter high concentrations
repeatedly, without knowing whether they are approaching
the source or lingering in an accumulation zone.

\suppressfloats[t]

\begin{figure*}[!t]
\centering
\includegraphics[width=\textwidth]{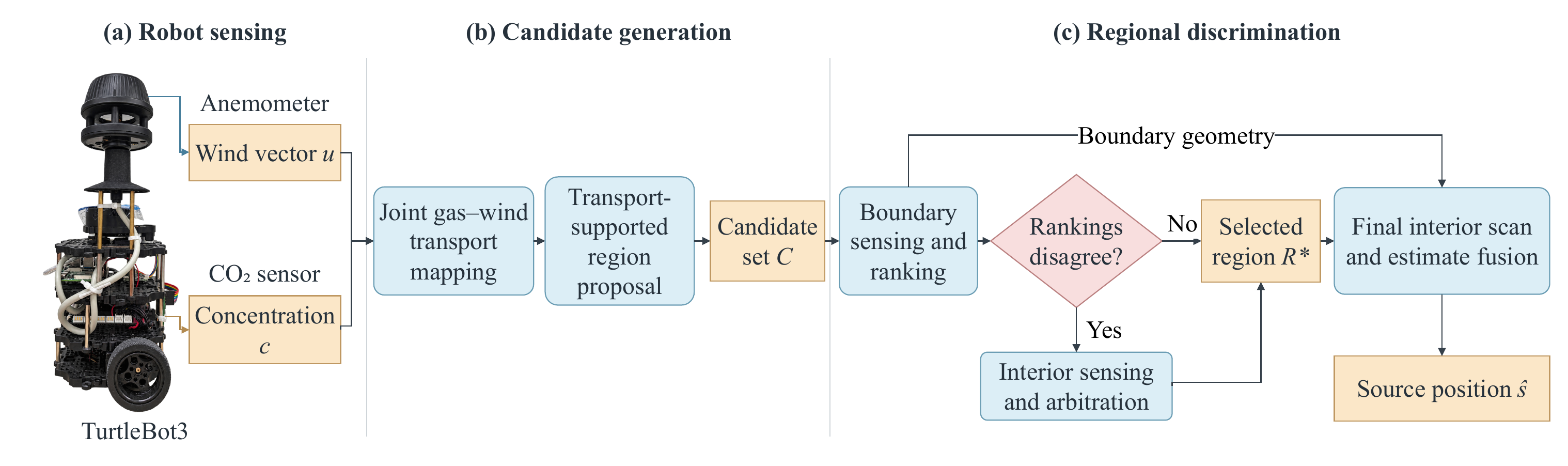}
\caption{Overview of STAR. (a) Each robot measures wind
  $\vect{u}$ and gas concentration $c$. (b) Joint transport mapping proposes
  candidate regions $\mathcal C$. (c) Boundary sensing ranks candidates,
  interior arbitration resolves disagreements to select $R^*$, and a
  final interior scan fused with boundary geometry yields $\hat{\vect{s}}$.}
\label{fig:method}
\end{figure*}

Robotic plume-tracking methods use local gas and wind observations to choose
the next search direction. In simulation, a learned policy
favors upwind motion during odor detection and crosswind search after brief gaps
in detection~\cite{singh2023plumes}, while another tracking
strategy combines local wind direction with the direction of odor motion inferred
from time-lagged correlations between two gas sensors~\cite{kadakia2022motion}.
In indoor environments with vortical airflow, recent gas and wind observations
can be used to guide adaptive search by indicating when to move upwind and
when to explore other directions~\cite{jing2026vortical}. One cooperative
search strategy combines airflow tracking with frontier exploration
indoors~\cite{wang2025priority}, and Liu and
Deng~\cite{liu2026odor} pool concentration gradients from multiple robots to
track the plume. While effective when local wind and concentration
gradients point reliably toward the source, these strategies remain sensitive to
obstacle-induced recirculation, where looping airflow and off-source gas pockets
redirect local cues away from the leak.

Rather than following local directional cues,
information-driven and probabilistic methods maintain a belief over the source
location to select informative sampling locations.
Semantic-GSL combines gas measurements with visual cues about potential gas
emitters in a particle filter and uses the resulting posterior to select the
next sampling location~\cite{park2026semantic}.
A distributed active-sensing method uses a Gramian-based criterion to guide
multiple robots as they estimate the location of a continuously emitting source
from local concentration measurements~\cite{pagano2025diffusive}.
Other planners score candidate destinations by
cumulative information along the path and path length~\cite{jin2025cumulative},
use mutual information to guide local search and switch to frontier
exploration at dead ends~\cite{kim2025dualmode}, or
group likely source locations into clusters, select one cluster to scan, and
use gas measurements collected in motion to update the source position
estimate~\cite{jin2024motion}.
In indoor environments with obstacles, PMFS evaluates candidate source
locations by comparing predicted gas detection probabilities with those
mapped from robot observations~\cite{ojeda2024pmfs}.
Yet these approaches infer the source from concentration
levels or detection probabilities, alongside visual priors or dispersion models.
In recirculating flow, both a nearby source and a distant source can produce
frequent detections in the same accumulation zone, leaving concentration- or
hit-based beliefs ambiguous because they do not
distinguish gas released locally from gas carried in by the flow.

Another line of work reconstructs spatial gas
distributions from mobile measurements.
Gaussian process regression predicts gas concentrations at unsampled locations
from measurements collected by multiple robots~\cite{kulbaka2025gdmnet},
and ADApprox estimates the gas concentration field by locally approximating the
advection--diffusion equation~\cite{bosel2025adapprox}.
While such maps describe where gas is present, elevated
mapped concentrations still reflect both local release and transported
accumulation, because concentration maps record where
gas collects rather than how wind transports it.

Environmental monitoring separates emission sources from
background gas by evaluating gas transport over regions, combining concentration
and wind measurements to examine whether more gas leaves a region than enters
it.
Airborne methane surveys measure methane concentration and horizontal wind
along successive flight loops at several altitudes around a predefined target
region, where net transport across its boundary provides
an estimate of the regional emission rate~\cite{conrad2023methane}.
At larger scales, combining satellite observations of
carbon monoxide with wind fields gives an estimate of horizontal gas transport,
whose divergence enters a mass balance for estimating regional
emissions~\cite{li2025shanxi}.
These methods estimate emissions for specified regions,
such as industrial sites. In robotic gas source localization, by contrast, no
regions are given in advance, so a candidate-proposal stage is needed to
identify potential source regions.

To bring regional transport evaluation to robotic leak
localization, we present Sensing
Transport Across Regions (STAR), a hierarchical multi-robot method shown in
Fig.~\ref{fig:method}.
From paired concentration and wind measurements surveyed across the
workspace, STAR proposes candidate regions, compares inflow and outflow along
their boundaries while sampling interiors when rankings
disagree, and then fuses boundary and interior cues to estimate the source
position within the selected region. The main
contributions of this work are as follows:
\begin{enumerate}
\setlength{\itemsep}{2pt}
\setlength{\parsep}{0pt}

\item A transport-based candidate proposal method that
maps joint concentration--wind moments and selects complementary regions from
positive transport divergence.

\item A regional selection and source-estimation
strategy that ranks candidates by boundary gas transport, resolves ranking
disagreements through selective interior sampling, and fuses boundary and
interior cues to locate the source.

\item Validation in simulations across four obstacle
layouts and two dispersion models, together with real-world localization
experiments using four TurtleBot3 Burger robots.
\end{enumerate}

\section{Problem Formulation}
\label{sec:problem}
\subsection{Problem Definition}
A team of ground robots searches for a single active gas source.
The source occupies an unknown, fixed position \mbox{$\vect{s}\in\mathbb{R}^2$}
in the free space of a known obstacle map.
The objective is to estimate $\vect{s}$ within a time budget $B$ that includes
travel and sensing.

For sample $j$, robot $i_j$ records gas concentration $c_j$ and horizontal
wind velocity $\vect{u}_j$ at position $\vect{x}_j$ and time $t_j$.
All robots sample at a fixed height $z_0$ and express wind velocity in the map frame.
The observation history available to the team by time $t$ is
\begin{equation}
 \mathcal H_t=
 \left\{(\vect{x}_j,t_j,c_j,\vect{u}_j,i_j)\;\middle|\;t_j\leqslant t\right\}.
 \label{eq:observations}
\end{equation}
The robots use the map and $\mathcal H_t$ to choose where to sample next.
The planar localization error is $\|\hat{\vect{s}}-\vect{s}\|_2$, where
$\hat{\vect{s}}$ is the reported source estimate.

\suppressfloats[t]
\begin{figure}[t]
\centering
\setlength{\abovecaptionskip}{2pt}
\includegraphics[width=\columnwidth]{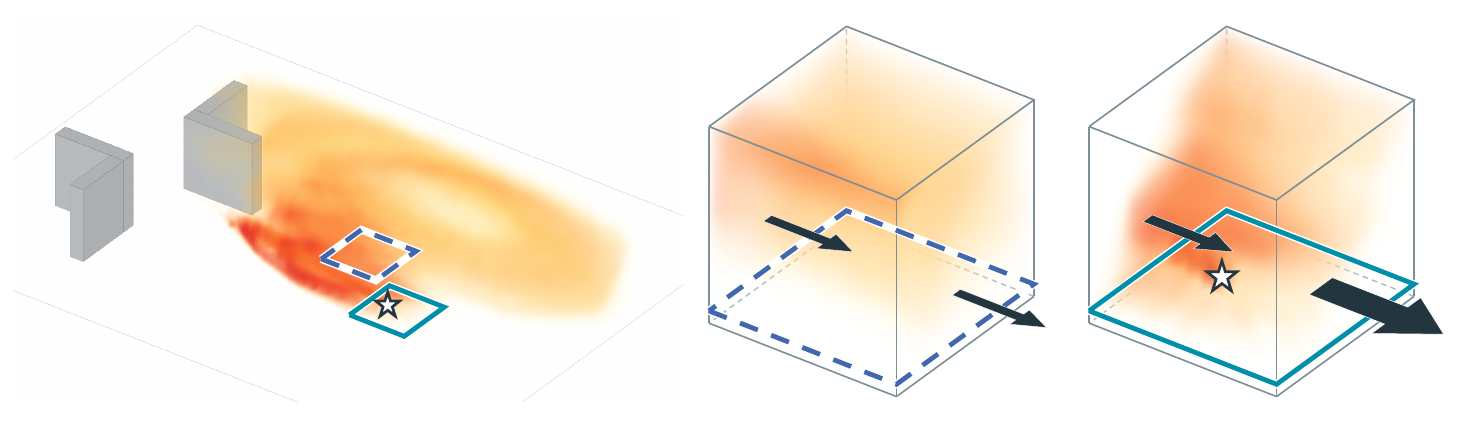}
\caption{Gas inflow and outflow across the boundaries of a source-free
region and a region containing the source.}
\label{fig:boundary-transport}
\end{figure}

\subsection{Hierarchical Source Estimation}
\label{sec:planar-balance}
As mentioned in Section~\ref{sec:introduction}, plume-tracking methods that
rely on local upwind cues may have difficulty locating the release point in
recirculating flows such as those illustrated in Fig.~\ref{fig:teaser}.
High concentrations may occur both in a region containing the source and in
a source-free region where transported gas accumulates.
Comparing how much gas enters and leaves a region provides evidence for
distinguishing these cases.
Fig.~\ref{fig:boundary-transport} compares two regions in the same trial.
In the source-free region, mean inflow and outflow nearly balance.
In the region containing the source, mean outflow exceeds mean inflow.

The initial survey identifies a finite set $\mathcal C$ of connected
candidate regions for boundary measurements.
The regional objective is to select a candidate $R^*\in\mathcal C$ that
contains the source, and the point-level objective is to obtain a source
position estimate $\hat{\vect{s}}\in R^*$.

For a candidate region $R\in\mathcal C$, consider gas transport across its
boundary $\partial R$ in the sensing plane.
At time $t$, the local gas concentration $c$ and horizontal wind velocity
$\vect{u}$ define the advective flux $\vect{J}=c\vect{u}$~\cite{westra2024hydrogen}.
At each boundary point, let $\vect{n}$ denote the outward unit normal and
$\theta$ the angle between $\vect{u}$ and $\vect{n}$.
The signed normal flux is $j_n=\vect{J}\cdot\vect{n}=c\|\vect{u}\|\cos\theta$~\cite{xing2025shipflux}.
Positive $j_n$ indicates outflow from $R$, negative $j_n$ indicates inflow,
and $j_n=0$ when the wind is tangent to the boundary.
Integrating the outward and inward contributions separately gives the
corresponding transport rates
\begin{equation}
 \begin{aligned}
  \Phi_{\mathrm{out}}(R,t)&=\oint_{\partial R}\max\{j_n,0\}\,d\ell,\\
  \Phi_{\mathrm{in}}(R,t)&=\oint_{\partial R}\max\{-j_n,0\}\,d\ell.
 \end{aligned}
 \label{eq:directional-transport}
\end{equation}

These rates vary as concentration and wind change during a scan.
At the sensing height, we retain horizontal advection and source
input in the transport equation~\cite{jia2025puff} and omit vertical exchange
and unresolved diffusive transport. The resulting planar balance is
$\partial_t c+\nabla_h\cdot\vect{J}=q$, where $\nabla_h$ acts in the
horizontal plane and $q$ is the local source input.
Let $M_R=\int_R c\,dA$ denote the planar gas inventory and $Q_R=\int_R q\,dA$
the source input integrated over $R$.
Integrating this planar balance over the fixed region $R$ accounts
for the change in inventory~\cite{park2025diurnal}. Averaging over a scan of
duration $T$ gives
\begin{equation}
 \frac{1}{T}\int_0^T
 \bigl(\Phi_{\mathrm{out}}-\Phi_{\mathrm{in}}\bigr)\,dt
 =\frac{1}{T}\int_0^T Q_R(t)\,dt-\frac{\Delta M_R}{T},
 \label{eq:massbalance}
\end{equation}
where $\Delta M_R=M_R(T)-M_R(0)$ is the change in inventory during the scan.

Mean net outflow approximates mean planar source input when both
the inventory change rate $|\Delta M_R|/T$ and the net contribution of the
omitted terms are small relative to the mean horizontal advective transport
rate over the scan.
A source-free region may also exhibit net outflow as previously accumulated
gas leaves it.

\section{Method}
\label{sec:method}

Following the hierarchical formulation in Section~\ref{sec:planar-balance},
STAR first proposes a set of candidate source regions from an initial survey
of gas concentration and wind.
The robots then scan the boundary of each candidate in turn and compare the
regions by net export relative to total exchange. Boundary sensing and ranking
yield a provisional selection $R_0$. When the survey and boundary rankings
disagree, the robots sample inside the competing regions before selecting the
final region $R^*$.
STAR then estimates the source
position within $R^*$ by combining the location of an interior concentration
peak with an upwind position estimate derived from the boundary measurements.

\begin{figure*}[!t]
\vspace*{5pt}
\centering
\includegraphics[width=\linewidth,height=40mm,keepaspectratio]{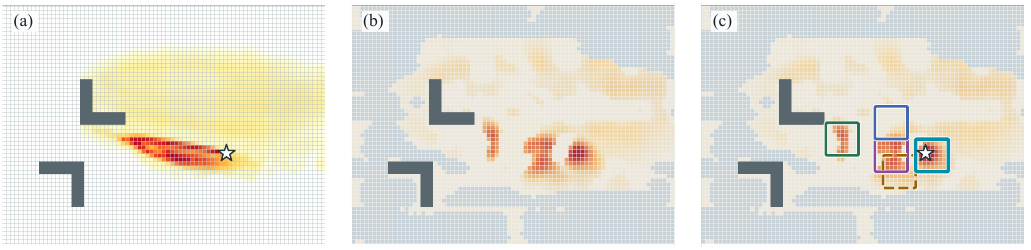}

\caption{Candidate generation on a 1~m grid. (a) Time-averaged
  gas concentration field, where the white star marks the source. (b) Proposal
  support $m(\vect{x})$ after the 720~s survey, with unsupported free cells
  shaded in blue-gray. (c) Five complementary candidate regions $\mathcal C$,
  led by the cyan region.}
\label{fig:frontend_case}
\end{figure*}

\subsection{Candidate Generation from Gas Transport}
\label{sec:proposal}

\subsubsection{Mapping transport from paired observations}
During the initial survey, the robots collect paired measurements of gas
concentration and horizontal wind along back-and-forth sweeps.
Around recent gas detections, STAR assigns additional sampling targets along
and across the local wind direction, giving priority to an upwind target
while at least one robot continues its sweep.
At the survey deadline $T_{\rm exp}$, STAR constructs the transport map from
the observation history $\mathcal H_{T_{\rm exp}}$.

At each survey location, the product $c_j\vect{u}_j$ gives the local planar
transport vector.
To estimate concentration and planar transport at a free-space cell
$\vect{x}$, STAR computes the joint transport moments as weighted averages
of $c_j$ and $c_j\vect{u}_j$:
\begin{equation}
 \hat c(\vect{x})=\frac{\sum_j w_j(\vect{x})c_j}{W(\vect{x})},\qquad
 \hat{\vect{J}}(\vect{x})=\frac{\sum_j w_j(\vect{x})c_j\vect{u}_j}{W(\vect{x})}.
 \label{eq:moment}
\end{equation}
Here $w_j(\vect{x})\geqslant 0$ is the spatial weight of observation $j$ at
cell $\vect{x}$, and the estimates are defined where
$W(\vect{x})=\sum_j w_j(\vect{x})>0$.
STAR uses a Gaussian kernel aligned with the local wind
and propagates the weights along paths through free space~\cite{ojeda2024pmfs}.
The weights decay more slowly along the wind axis than across it.

At each grid cell $\vect{x}$, let $\bar w_j(\vect{x})=w_j(\vect{x})/W(\vect{x})$
denote the normalized weight of observation $j$, and let
$\hat{\vect{u}}(\vect{x})=\sum_j\bar w_j(\vect{x})\vect{u}_j$ denote the
weighted mean wind vector.
The transport estimate in~\eqref{eq:moment} can then be written as
\begin{equation}
 \hat{\vect{J}}(\vect{x})=\hat c(\vect{x})\,\hat{\vect{u}}(\vect{x})
   +\sum_j\bar w_j(\vect{x})
   \bigl(c_j-\hat c(\vect{x})\bigr)
   \bigl(\vect{u}_j-\hat{\vect{u}}(\vect{x})\bigr).
 \label{eq:covariance}
\end{equation}
The second term is the weighted empirical covariance between concentration
and each horizontal wind component at $\vect{x}$.
It retains the contribution of wind directions and speeds that coincide
with elevated concentration readings.

\subsubsection{Selecting complementary regions}
Fig.~\ref{fig:frontend_case} shows the concentration map, the resulting
proposal support, and the five selected candidates.
Positive divergence of the mapped transport indicates local net export and
provides a cue for where to measure a candidate boundary.
STAR evaluates divergence only where the cell and its face-adjacent free
neighbors have sufficient survey support.
Wall faces contribute zero normal transport.
STAR smooths the signed divergence over supported cells, preserving its sum,
and normalizes the positive part to obtain the proposal support $m(\vect{x})$.

Several overlapping regions can cover the same area of strong export.
To retain alternative source locations within the limit of $K$ candidates,
STAR selects each region according to the support it adds beyond those
already selected.
At step $k$, it chooses
\begin{equation}
 R_k=\argmax_R\;\sum_{\vect{x}\in R\setminus U_{k-1}}m(\vect{x}),
 \qquad U_{k-1}=\bigcup_{i=1}^{k-1}R_i,
 \label{eq:proposals}
\end{equation}
where $U_0=\varnothing$ and $R$ ranges over the remaining candidate regions
clipped to connected free space.
Selection ends when $K$ regions are chosen or no remaining region
adds positive support.
The candidate set $\mathcal C$ is then fixed.
The proposal order determines the sequence of boundary visits and supplies
the survey ranking used in regional discrimination.

\begin{figure*}[!t]
\vspace*{5pt}
\centering
\includegraphics[width=\textwidth]{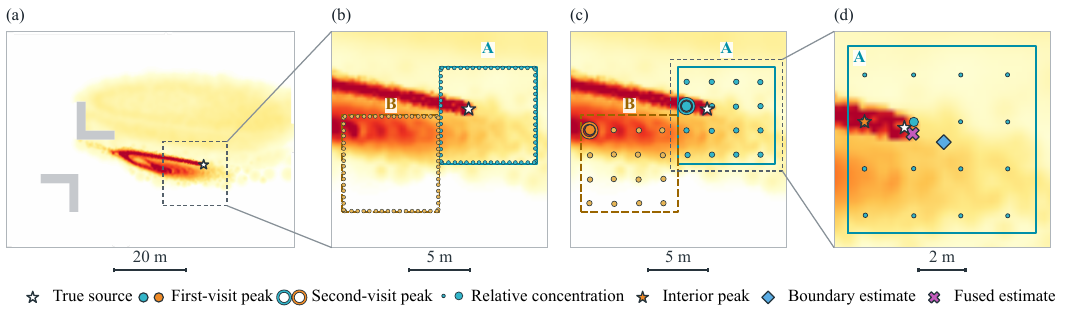}
\caption{Regional discrimination and source estimation for
  the trial in Fig.~\ref{fig:frontend_case}. (a) Mean gas concentration and
  zoomed area. (b) Boundary sampling along competing regions A and B.
  (c) Two-visit interior arbitration, which retains region A as $R^*$.
  (d)~Final interior scan and fused source estimate $\hat{\vect{s}}$ in region A.}
\label{fig:geometry}
\end{figure*}

\subsection{Regional Discrimination from Boundary Measurements}
\label{sec:regional}
A source-free region can exhibit net outflow as previously accumulated gas
disperses, as the inventory term in~\eqref{eq:massbalance} shows.
STAR therefore measures how much gas enters and leaves each candidate over
repeated boundary sweeps.
These measurements allow the team to compare the outward imbalance across
regions while accounting for the total gas exchange at each boundary.

\subsubsection{Measuring net export and total exchange}

The robots visit candidates in proposal order, divide each boundary into
segments, and distribute the accessible segments among the team.
Fig.~\ref{fig:geometry}(b) shows the boundary sampling locations for two candidates.
They scan each boundary four times.
Let segment $g$ have length $\ell_g$ and outward unit normal $\vect{n}_g$.
For region $R_k$ and sweep $r$, let $\mathcal I_{kgr}$ index the readings
collected on that segment.
The estimated transport through the segment is
\begin{equation}
 f_{kgr}=\frac{\ell_g}{|\mathcal I_{kgr}|}
 \sum_{j\in\mathcal I_{kgr}}c_j(\vect{u}_j\cdot\vect{n}_g).
 \label{eq:gate}
\end{equation}
Inflow and outflow on the same segment can cancel when its readings are averaged.
For each sweep, we define the net export $N_{kr}$ and total exchange $E_{kr}$
over the sampled segments as
\begin{equation}
 N_{kr}=\sum_g f_{kgr},\qquad E_{kr}=\sum_g |f_{kgr}|.
 \label{eq:boundary}
\end{equation}
In terms of the directional transport rates in~\eqref{eq:directional-transport},
net export corresponds to measured outflow minus inflow, and total exchange
corresponds to their sum.
Let $\mathcal A_k$ index the sweeps used for region $R_k$.
STAR takes the median of each quantity separately,
\begin{equation}
 N_k=\med_{r\in\mathcal A_k}(N_{kr}),\qquad
 E_k=\med_{r\in\mathcal A_k}(E_{kr}).
 \label{eq:medians}
\end{equation}

\subsubsection{Ranking regions by net export relative to exchange}
Two regions can have the same positive net export even when much more gas
enters and leaves one of them.
In the region with greater exchange, the outward imbalance accounts for a
smaller share of the gas transported across the boundary.
STAR captures this distinction with the regularized net-transport score
\begin{equation}
 S_k=\frac{N_k}{E_k+\lambda},\qquad\lambda>0.
 \label{eq:score}
\end{equation}
The regularizer $\lambda=0.2$~ppm\,m$^2$/s attenuates the score when measured
exchange is weak.
STAR provisionally selects the region ranked first by $S_k$
and denotes it by $R_0$.

\emph{Sufficient condition for the provisional region to contain the source.}
To relate measured planar export to source input, consider a reference
column over $R_k$ of height $H$ that includes the sensing height $z_0$.
Let $q_{kr}$ be the mean mass release rate in the column during sweep $r$,
divided by $\kappa H$, where $\kappa$ converts ppm to mass concentration.
The discrepancy $e_{kr}=|N_{kr}-q_{kr}|$ includes changes in stored gas,
transport unobserved at the sensing plane, and sampling error.

For the regions ranked by $S_k$, assume that the source lies
entirely inside or entirely outside each corresponding column.
Suppose one source-containing region $h$ satisfies both $q_{hr}\geqslant q_-$
and $e_{hr}\leqslant\epsilon_h$ on the same strict majority of
sweeps in $\mathcal A_h$.
Suppose also that each source-free region $j$ satisfies
$e_{jr}\leqslant\epsilon_0$ on a strict majority of sweeps in $\mathcal A_j$.
These three bounds are specified independently of the observed
regional scores.
If the median total exchange $E_h$ in region $h$ satisfies
\begin{equation}
 \frac{q_- - \epsilon_h}{E_h+\lambda}>
 \frac{\epsilon_0}{\epsilon_0+\lambda},
 \label{eq:containment}
\end{equation}
then the provisional region $R_0$ contains the source.

\proof
On a strict majority of sweeps in $\mathcal A_h$,
$N_{hr}\geqslant q_{hr}-e_{hr}\geqslant q_- -\epsilon_h$.
Hence the median satisfies $N_h\geqslant q_- -\epsilon_h$.
In any source-free region $j$, $q_{jr}=0$ gives
$N_{jr}\leqslant\epsilon_0$ on a strict majority of sweeps, so $N_j\leqslant\epsilon_0$.
Taking medians in $N_{jr}\leqslant E_{jr}$ from~\eqref{eq:boundary}
also gives $N_j\leqslant E_j$. Thus
\[
 \begin{aligned}
 (\epsilon_0+\lambda)N_j
 &=\epsilon_0 N_j+\lambda N_j\\
 &\leqslant\epsilon_0 E_j+\lambda\epsilon_0
 =\epsilon_0(E_j+\lambda).
 \end{aligned}
\]
Dividing by $(E_j+\lambda)(\epsilon_0+\lambda)>0$ gives
$S_j\leqslant\epsilon_0/(\epsilon_0+\lambda)$.
By~\eqref{eq:containment}, $S_h\geqslant(q_- -\epsilon_h)/(E_h+\lambda)>S_j$
for every source-free region $j$. Hence $R_0$ contains the source.

\subsubsection{Interior sensing and arbitration}

The robots measure boundary net export during a mission, but
the regional source input $q_{kr}$ needed to evaluate the discrepancy $e_{kr}$
is unknown. To decide whether to collect additional interior measurements,
STAR compares the regions ranked first by proposal support, net export $N_k$,
and the regularized score $S_k$.
If the rankings agree, STAR retains $R_0$ as the final region $R^*$.
If they disagree, the robots revisit the distinct leading regions and $R_0$
in proposal order.
Denote this set of competing regions by $\mathcal P$.

The robots visit each region in $\mathcal P$ twice and sample interior
stations such as those shown in Fig.~\ref{fig:geometry}(c).
Continued release motivates checking whether a strong concentration peak
recurs at a similar location.
At each station, STAR pools the concentration readings from both visits and
takes their 90th percentile.
The largest station value defines the regional peak strength $Q_k$.
STAR also identifies the peak location on each visit separately and uses
the distance between the two locations to assess spatial repeatability.
The region with the largest $Q_k$ becomes $R^*$ if
$Q_k\geqslant1$~ppm and the peak locations from the two
visits are at most 1~m apart.
Otherwise, STAR retains $R_0$ as $R^*$.

\begin{figure}[!t]
\vspace*{5pt}
\centering

\includegraphics[width=0.88\columnwidth]{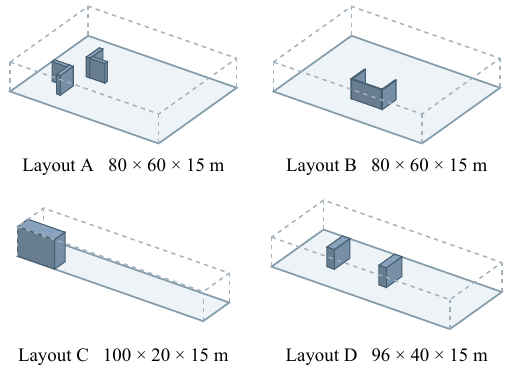}
\caption{Obstacle layouts and domain dimensions for the four simulation
environments used to evaluate STAR.}
\label{fig:scenes}
\end{figure}

\subsection{Source Estimation within the Selected Region}
\label{sec:point}
The balance in~\eqref{eq:massbalance} integrates source input over $R^*$,
leaving the release position within the region undetermined.
STAR estimates this position using two cues.
A final interior scan locates a concentration peak.
The boundary readings already collected in $R^*$ provide a second position
estimate from the locations and wind directions at which gas leaves the region.
Fig.~\ref{fig:geometry}(d) shows both estimates and the resulting source
position.

\begin{figure*}[!t]
\vspace*{4pt}
\centering

\includegraphics[width=\linewidth]{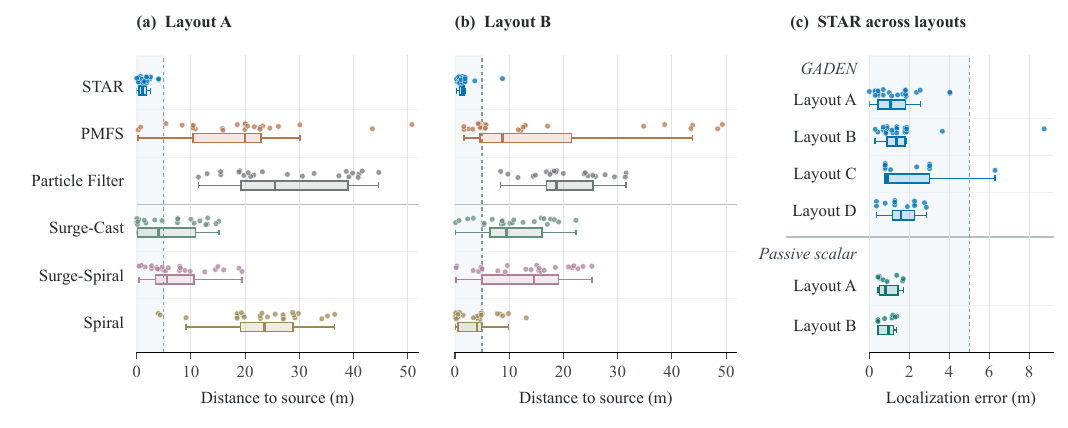}
\caption{(a)--(b) Distances to the source for six methods in GADEN layouts A and B.
(c) STAR localization errors across layouts and dispersion models.}
\label{fig:results}
\end{figure*}

\begin{table*}[!t]
\setlength{\abovecaptionskip}{2pt}
\centering
\fontsize{8}{9.4}\selectfont
\renewcommand{\arraystretch}{0.96}
\setlength{\tabcolsep}{4pt}
\caption{STAR localization across obstacle layouts and dispersion models}
\label{tab:stages}

\begin{tabularx}{\linewidth}{@{}l *{6}{C}@{}}
\toprule
  & \multicolumn{4}{c}{GADEN} & \multicolumn{2}{c}{Passive scalar}\\
\cmidrule(lr){2-5}\cmidrule(lr){6-7}
Metric & Layout A & Layout B & Layout C & Layout D & Layout A & Layout B\\
\midrule
Mean localization error (m)   & 1.32   & 1.62   & 1.96   & 1.64   & 0.97   & 0.88\\
Point estimates within 5 m    & 24/24  & 23/24  & 11/12  & 12/12  & 8/8    & 8/8\\
Final region contains source  & 24/24  & 23/24  & 11/12  & 12/12  & 8/8    & 8/8\\
Mean mission time (s)         & 1633.7 & 1774.6 & 1762.7 & 1594.8 & 1493.5 & 1732.5\\
\bottomrule
\end{tabularx}
\end{table*}

\subsubsection{Interior concentration peak}
The robots make a separate final scan inside $R^*$, collecting more
concentration readings per station than during interior arbitration.
STAR computes the 90th percentile of concentration at each sampled location.
The location with the highest value gives the interior peak estimate
$\vect{p}_{\mathrm p}$.

\subsubsection{Boundary-derived position and fusion}
For each boundary reading with positive outward transport, STAR traces a ray
from the measurement position in the local upwind direction and clips it to
the nominal region square.
Let $\mathcal I_{\mathrm{out}}$ index the readings that yield nonempty segments.
For each retained boundary reading $j$, $\vect{b}_j$ is the midpoint of its
upwind segment. A stronger outward transport reading gives its midpoint a
larger weight $a_j$.
The boundary estimate $\vect{p}_{\mathrm b}$ is the weighted mean of these
midpoints,
\begin{equation}
 \vect{p}_{\mathrm b}=
 \frac{\sum_{j\in\mathcal I_{\mathrm{out}}}a_j\vect{b}_j}
      {\sum_{j\in\mathcal I_{\mathrm{out}}}a_j}.
 \label{eq:boundarypoint}
\end{equation}
To compute $a_j$, STAR divides the outward transport of reading $j$ by the
median over the retained readings and takes the logarithm of one plus this ratio.

When both position estimates are available, STAR reports
\begin{equation}
 \hat{\vect{s}}=\operatorname{proj}_{R^*}
 \!\left[\vect{p}_{\mathrm b}
 +\alpha(\vect{p}_{\mathrm p}-\vect{p}_{\mathrm b})\right].
 \label{eq:point}
\end{equation}
The boundary estimate moves a fixed fraction $\alpha$ of the way toward the
interior concentration peak before projection onto the connected free space of $R^*$.
If only one position estimate is available, STAR projects that estimate into
$R^*$ and reports the resulting coordinate.

\setlength{\dbltextfloatsep}{8pt plus 2pt minus 2pt}
\setlength{\dblfloatsep}{6pt plus 2pt minus 2pt}
\setlength{\textfloatsep}{8pt plus 2pt minus 2pt}
\section{Experiments and Results}
\label{sec:experiments}

\subsection{Experimental Setup and Evaluation Protocol}
\label{sec:setup}
\label{sec:metrics}
\subsubsection{Scenes and configuration}

\looseness=-1 The four obstacle layouts in Fig.~\ref{fig:scenes} create conditions
in which gas may accumulate away from its source. Repeated detections in such a
region give the robots little indication of whether they are approaching the
release. We use these layouts to test whether STAR can distinguish the source region from other regions where gas accumulates.

In layout A, two L-shaped walls allow gas to recirculate, so a robot can encounter
the plume repeatedly without moving closer to the source. In layout B, we place
sources deep inside a U-shaped cavity, near its opening, and in the surrounding
open space. Layout C has a one-sided channel expansion, with release positions
upstream and downstream of the expansion. Layout D has two rectangular columns in
tandem, with release positions in the gap between them and downstream of the second column.

We vary the source position and gas release sequence in each layout with the
3D gas dispersion simulator \href{https://github.com/MAPIRlab/gaden}{GADEN}.
We also generate passive scalar concentration fields with
\href{https://doc.openfoam.com/2212/tools/processing/solvers/rtm/basic/scalarTransportFoam/}{scalarTransportFoam}
using the corresponding wind fields. In total, we construct 88 simulation cases
across the four layouts.

Fig.~\ref{fig:results}(a) and~(b) compare STAR with PMFS~\cite{ojeda2024pmfs}, a particle
filter (PF), and three reactive methods (Surge-Cast, Surge-Spiral, and Spiral).
All methods share the same source position, gas release sequence, and wind field. Each simulated
trial uses a continuous concentration sequence without looping.

Each method uses four ground robots to sample gas and wind within
a 3000~s budget for travel and sensing. In PMFS, each robot independently updates
its source location posterior from its own measurements. We use the first source
position declared by any robot. If no robot declares a source within the budget,
we use the estimate with the smallest posterior variance. All other PMFS
parameters match those in the original study~\cite{ojeda2024pmfs}. STAR uses
the first 720~s for the initial survey, then evaluates up to five candidate regions.
Table~\ref{tab:simulation-parameters} summarizes the parameter settings used in
the simulation trials, from candidate generation through source estimation.

\begin{table}[!t]
\centering
\caption{STAR parameter settings for the simulation experiments}
\label{tab:simulation-parameters}
\footnotesize
\setlength{\tabcolsep}{3pt}
\renewcommand{\arraystretch}{1.03}

\begin{tabular*}{\linewidth}{@{\extracolsep{\fill}}llr@{}}
\toprule
Stage & Parameter & Value\\
\midrule
Candidate generation & Candidate limit $K$ & 5\\
Regional discrimination & Sweeps per boundary & 4\\
 & Net-transport regularizer $\lambda$ & 0.2~ppm\,m$^2$/s\\
Interior arbitration & Visits per competing region & 2\\
Interior sensing & Concentration quantile level & 90\%\\
Source estimation & Interior peak weight $\alpha$ & 0.35\\
\bottomrule
\end{tabular*}
\end{table}

\subsubsection{Evaluation metrics}
In Table~\ref{tab:components}(a), proposal recall at $K$ records whether the union of the first $K$ candidates,
each clipped to free space, contains the true source $\vect{s}$.
Region containment records whether the selected region contains the source.
Localization error $e=\|\hat{\vect{s}}-\vect{s}\|_2$ is the planar distance
from the estimated position to the true source.
We report the fraction of all simulation trials with $e\leqslant5$~m
and the mean error over trials.
For all three reactive methods, we report the minimum planar
distance from the known source to any recorded robot position during the trial.
Mission time includes travel and sensing.
For the physical robot trials, we report how often the selected region contains
the source and the mean planar localization error.

\begin{table}[!t]
\centering
\caption{Candidate generation, regional discrimination, and source estimation}
\label{tab:components}
\footnotesize
\setlength{\tabcolsep}{3pt}
\renewcommand{\arraystretch}{1.03}

\begin{tabular*}{\linewidth}{@{\extracolsep{\fill}}lrrr@{}}
\toprule
\multicolumn{4}{@{}l}{\textit{(a) Candidate generation}}\\
Input & Recall@1 & Recall@3 & Recall@5\\
\midrule
Concentration & 34/72 & 48/72 & 58/72\\
Joint transport moments & 58/72 & 68/72 & 70/72\\
\bottomrule
\end{tabular*}
\par\smallskip

\begin{tabular*}{\linewidth}{@{\extracolsep{\fill}}lr@{}}
\toprule
\multicolumn{2}{@{}l}{\textit{(b) Regional discrimination}}\\
Selection method & Contains source\\
\midrule
First proposal & 58/72\\
Boundary concentration & 26/72\\
Net export $N_k$ & 61/72\\
Regularized net-transport score $S_k$ & 65/72\\
Final region $R^*$ & 70/72\\
\bottomrule
\end{tabular*}
\par\smallskip

\begin{tabular*}{\linewidth}{@{\extracolsep{\fill}}lrrr@{}}
\toprule
\multicolumn{4}{@{}l}{\textit{(c) Boundary shape and provisional region containment}}\\
Ranking & Square & Circle & Triangle\\
\midrule
Boundary concentration & 18/48 & 20/48 & 20/48\\
Regularized net-transport score $S_k$ & 46/48 & 42/48 & 37/48\\
\bottomrule
\end{tabular*}
\par\smallskip

\begin{tabular*}{\linewidth}{@{\extracolsep{\fill}}lr@{}}
\toprule
\multicolumn{2}{@{}l}{\textit{(d) Source estimation}}\\
Estimator & Mean error (m)\\
\midrule
Region center & 1.777\\
Interior peak estimate & 2.038\\
Boundary estimate & 1.864\\
STAR returned estimate & 1.471\\
\bottomrule
\end{tabular*}
\par\smallskip
{\raggedright Parts (a) and (b) use all 72 GADEN trials across
layouts A--D, and parts (c) and (d) use the 48 trials in layouts A and B.\par}
\end{table}

\subsection{Overall Localization Performance}
\label{sec:overall}

Fig.~\ref{fig:results}(a) and~(b) show that STAR achieves a lower mean
localization error than PMFS. PMFS records a hit or a miss
for each gas sampling window and compares the observed map of hit probabilities
with the map predicted for each candidate source~\cite{ojeda2024pmfs}. In
recirculating flow, a nearby source and a distant source can both produce
frequent detections at the same location. If their predicted hit probabilities
there are similar, repeated hits at that location provide little evidence for
choosing between them.

STAR estimates inward and outward gas transport from repeated
measurements along each candidate boundary. Gas that enters and then leaves a
source-free region contributes to both terms. When inflow and outflow nearly
balance, net outflow remains small relative to total exchange even where the
robots frequently detect gas.

\begin{figure*}[!t]
\vspace*{5pt}
\centering
\includegraphics[width=\linewidth]{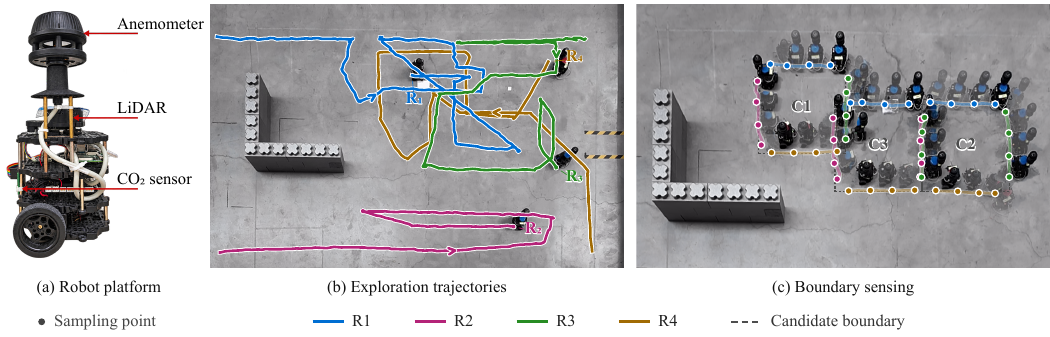}
\caption{Indoor experiments with four TurtleBot3 Burger robots.
  (a) Sensor platform.
  (b) Exploration paths.
  (c) Boundary sampling around C1--C3.
  Translucent robot images show earlier sampling times.}
\label{fig:physical}
\end{figure*}

\label{sec:additional}
\label{sec:results}

Across the obstacle layouts and dispersion models in
Table~\ref{tab:stages} and Fig.~\ref{fig:results}(c), STAR uses the same rules
for regional discrimination and source estimation, placing nearly all point
estimates within 5~m of the source. Under the continuum advection--diffusion
fields of the passive scalar trials, STAR selects a source-containing region
in all trials, with a maximum localization error of 1.70~m.

\subsection{Component Analysis}
\label{sec:components}

\subsubsection{Candidate generation}
We use the same survey observations, spatial weights, and proposal
rules for both inputs in Table~\ref{tab:components}(a). Joint transport moments
place a source-containing region first more often than concentration alone,
and the recall advantage persists as the candidate list expands.

\suppressfloats[t]
\subsubsection{Regional discrimination}
Within each trial, the three boundary rankings in
Table~\ref{tab:components}(b) use the same candidate regions and the same
boundary measurements recorded before interior arbitration.
Net export $N_k$ distinguishes outward from
inward transport and selects a source-containing region more often than boundary
concentration. The regularized score $S_k$, which measures net export relative
to total exchange, selects a source-containing region most often.

For square, circular, and triangular boundaries in
Table~\ref{tab:components}(c), ranking by $S_k$ selects a source-containing
region more often than ranking by boundary concentration, showing that STAR
can use different closed boundaries for regional discrimination.

\subsubsection{Source estimation within the selected region}

Advection carries gas away from the release, and recirculation can carry
it past the same station repeatedly. The strongest sampled concentration
peak can therefore occur away from the source. At an outflow location,
the wind gives the direction in which gas crosses the boundary. The
upwind segment extends that direction along a straight line even when
the flow turns inside the region. Its midpoint thus depends on the
region geometry, and the distance the gas travels from the source
remains unknown. STAR shifts the resulting boundary estimate a fixed
fraction toward the observed interior peak. In most trials, this shift
brings the estimate closer to the source.
Across the trials in Table~\ref{tab:components}(d), the fused estimate
has a lower mean error than either cue alone or the region center.

\subsection{Real-World Experiments with Physical Robots}
\label{sec:physical}

We evaluate STAR with four TurtleBot3 Burger robots in an indoor arena
with an L-shaped obstacle, a single CO$_2$ source, and airflow generated by a fan.
Each robot uses a CO$_2$ sensor to measure gas concentration, an anemometer to measure
local wind, and a planar LiDAR to estimate its pose, as shown in Fig.~\ref{fig:physical}(a).

Fig.~\ref{fig:physical}(b) shows the paths of the four robots during the initial survey.
We set $K=3$ for the \mbox{$6\,\mathrm{m}\times4\,\mathrm{m}$} arena, so the team
samples the boundaries of at most three candidate regions per trial.
The robots sample different edges of each region, as shown in Fig.~\ref{fig:physical}(c).
To compare candidates, STAR uses the local concentration and the wind component normal
to each edge to estimate transport into and out of each region.

We use the known source location only for evaluation after each trial.
STAR selects a region containing the source in all ten trials.
It then estimates the source location within each selected region,
with a mean planar localization error of 0.12~m across the ten estimates.

\section{Conclusion}
\label{sec:discussion}
\label{sec:conclusion}

This paper has presented STAR, a multi-robot method for locating a gas
source in recirculating airflow, where gas can accumulate away from the release
point. We have used paired concentration and wind measurements to propose candidate
regions and rank them by net outward gas transport relative to total exchange across
their boundaries. Within the selected region, we have combined the location of an
interior concentration peak with a position estimate derived from boundary
measurements. Simulations and physical robot experiments have demonstrated the
effectiveness of STAR in selecting source-containing regions and localizing gas
sources from onboard measurements.
We have so far ranked candidate regions using horizontal gas
transport alone, an approach we plan to extend by including vertical gas flux
measured by aerial robots.

\begingroup
\newcommand{\refpages}[2]{\mbox{pp.~#1--#2}}
\IEEEtriggeratref{9}

\endgroup


\begin{thebibliography}{19}
\bibitem{singh2023plumes}
S.~H. Singh, F.~van Breugel, R.~P.~N. Rao, and B.~W. Brunton,
\href{https://doi.org/10.1038/s42256-022-00599-w}{``Emergent behaviour and neural dynamics in artificial agents tracking odour plumes,''}
\emph{Nat. Mach. Intell.}, vol.~5, no.~1, \refpages{58}{70}, Jan. 2023.
\bibitem{kadakia2022motion}
  N.~Kadakia \emph{et al.},
  \href{https://doi.org/10.1038/s41586-022-05423-4}{``Odour motion sensing enhances navigation of complex plumes,''}
  \emph{Nature}, vol.~611, no.~7937, \refpages{754}{761}, Nov. 2022.
\bibitem{jing2026vortical}
M.~Jing, B.~Xin, M.~Wang, and W.~Bian,
\href{https://doi.org/10.1109/TASE.2026.3717087}{``Adaptive robotic source seeking in vortical indoor environments with sparse structural guidance,''}
\emph{IEEE Trans. Autom. Sci. Eng.}, vol.~23, \refpages{13608}{13621}, 2026.
\bibitem{wang2025priority}
M.~Wang, B.~Xin, M.~Jing, and Y.~Qu,
\href{https://doi.org/10.1109/TASE.2024.3524237}{``A priority-based multi-robot search algorithm for indoor source searching,''}
\emph{IEEE Trans. Autom. Sci. Eng.}, vol.~22, \refpages{10457}{10469}, 2025.
\bibitem{liu2026odor}
  W.~Liu and Y.~Deng,
  \href{https://doi.org/10.1109/TVT.2026.3670422}{``Goal-oriented semantic communication for multi-robots odor source localization,''}
  \emph{IEEE Trans. Veh. Technol.}, vol.~75, no.~8, \refpages{18787}{18792}, Aug. 2026.
\bibitem{park2026semantic}
H.~Park, H.~Jang, S.~Kim, J.~Lee, J.~Kim, and H.~Oh,
\href{https://doi.org/10.1109/LRA.2026.3746162}{``Semantic-GSL: Vision-language semantics for information-theoretic gas source localization,''}
\emph{IEEE Robot. Autom. Lett.}, vol.~11, no.~12, \refpages{14180}{14187}, Dec. 2026.
\bibitem{pagano2025diffusive}
F.~Pagano, N.~De~Carli, E.~Restrepo, A.~Marino, and P.~Robuffo Giordano,
\href{https://doi.org/10.1109/LRA.2025.3606376}{``Distributed multi-robot active-sensing of a diffusive source,''}
\emph{IEEE Robot. Autom. Lett.}, vol.~10, no.~10, \refpages{10807}{10814}, Oct. 2025.
\bibitem{jin2025cumulative}
  W.~Jin, H.~Leroy, N.~B\"osel-Schmid, and A.~Martinoli,
  \href{https://doi.org/10.1109/IROS60139.2025.11246224}{``Cumulative informative path planning for efficient gas source localization with mobile robots,''}
  in \emph{Proc. IEEE/RSJ Int. Conf. Intell. Robots Syst. (IROS)}, 2025, \refpages{18088}{18094}.
\bibitem{kim2025dualmode}
S.~Kim \emph{et al.},
\href{https://doi.org/10.1109/LRA.2024.3511375}{``Gas source localization in unknown indoor environments using dual-mode information-theoretic search,''}
\emph{IEEE Robot. Autom. Lett.}, vol.~10, no.~1, \refpages{588}{595}, Jan. 2025.
\bibitem{jin2024motion}
  W.~Jin and A.~Martinoli,
  \href{https://doi.org/10.1109/ICRA57147.2024.10611440}{``Sense in motion with belief clustering: Efficient gas source localization with mobile robots,''}
  in \emph{Proc. IEEE Int. Conf. Robot. Automat. (ICRA)}, 2024, \refpages{14909}{14916}.
\bibitem{ojeda2024pmfs}
P.~Ojeda, J.~Monroy, and J.~Gonzalez-Jimenez,
\href{https://doi.org/10.1109/TRO.2024.3426368}{``Robotic gas source localization with probabilistic mapping and online dispersion simulation,''}
\emph{IEEE Trans. Robot.}, vol.~40, \refpages{3551}{3564}, 2024.
\bibitem{kulbaka2025gdmnet}
  I.~Kulbaka, A.~Dutta, O.~P. Kreidl, L.~B{\"o}l{\"o}ni, and S.~Roy,
  \href{https://doi.org/10.1109/IROS60139.2025.11247142}{``GDM-Net++: Multi-robot 2D and 3D gas distribution mapping via deep Q-learning and Gaussian process regression,''}
  in \emph{Proc. IEEE/RSJ Int. Conf. Intell. Robots Syst. (IROS)}, 2025, \refpages{18103}{18109}.
\bibitem{bosel2025adapprox}
  N.~B\"osel-Schmid, W.~Jin, and A.~Martinoli,
  \href{https://doi.org/10.1109/IROS60139.2025.11246155}{``Physics-based gas mapping with nano aerial vehicles: The ADApprox algorithm,''}
  in \emph{Proc. IEEE/RSJ Int. Conf. Intell. Robots Syst. (IROS)}, 2025, \refpages{18080}{18087}.
\bibitem{conrad2023methane}
B.~M. Conrad, D.~R. Tyner, H.~Z. Li, D.~Xie, and M.~R. Johnson,
\href{https://doi.org/10.1038/s43247-023-01081-0}{``A measurement-based upstream oil and gas methane inventory for Alberta, Canada reveals higher emissions and different sources than official estimates,''}
\emph{Commun. Earth Environ.}, vol.~4, no.~1, Nov. 2023, Art.~no.~416.
\bibitem{li2025shanxi}
  X.~Li \emph{et al.},
  \href{https://doi.org/10.1038/s43247-025-02301-5}{``Space-based inversion reveals underestimated carbon monoxide emissions over Shanxi,''}
  \emph{Commun. Earth Environ.}, vol.~6, no.~1, May 2025, Art.~no.~357.
\bibitem{westra2024hydrogen}
  I.~M. Westra \emph{et al.},
  \href{https://doi.org/10.1038/s41598-024-76373-2}{``First detection of industrial hydrogen emissions using high precision mobile measurements in ambient air,''}
  \emph{Sci. Rep.}, vol.~14, no.~1, Oct. 2024, Art.~no.~24147.
\bibitem{xing2025shipflux}
  C.~Xing \emph{et al.},
  \href{https://doi.org/10.1038/s41377-025-01922-x}{``Fast-hyperspectral imaging remote sensing: Emission quantification of NO$_2$ and SO$_2$ from marine vessels,''}
  \emph{Light Sci. Appl.}, vol.~14, no.~1, Sep. 2025, Art.~no.~308.
\bibitem{jia2025puff}
  M.~Jia, R.~Fish, W.~S. Daniels, B.~Sprinkle, and D.~Hammerling,
  \href{https://doi.org/10.1038/s41598-025-99491-x}{``A fast and lightweight implementation of the Gaussian puff model for near-field atmospheric transport of trace gasses,''}
  \emph{Sci. Rep.}, vol.~15, no.~1, May 2025, Art.~no.~18710.
\bibitem{park2025diurnal}
  J.~Park \emph{et al.},
  \href{https://doi.org/10.1038/s43247-025-02272-7}{``Tropospheric nitrogen dioxide levels vary diurnally in Asian cities,''}
  \emph{Commun. Earth Environ.}, vol.~6, no.~1, May 2025, Art.~no.~389.
\end{thebibliography}
\end{document}